\documentclass[10pt,twocolumn]{article}

\usepackage{textcomp}
\usepackage{xurl}
\usepackage{url}
\usepackage{enumitem}
\setlist{nosep}
\usepackage{xcolor}
\usepackage{amsmath}
\usepackage{booktabs} 
\usepackage[noadjust]{cite}

\usepackage{subfig}

\usepackage[T1]{fontenc} 
\usepackage{amsmath}
\usepackage{multirow} 

\usepackage[cmintegrals]{newtxmath}
\usepackage{bm}
\usepackage{chemformula}
\usepackage{chemformula}
\usepackage[version=4]{mhchem}
\usepackage{stfloats}
\usepackage{xcolor}
\usepackage{array}

\usepackage{multirow}
\usepackage{bm}
\usepackage{url}
\providecommand{\hypersetup}[1]{\relax}

\hypersetup{pdftitle={Fusion-Enhanced Hyperspectral Sensor Imaging with Hybrid ML-DL for Detecting Artificial Neelam mango Ripening},
pdfsubject={Typesetting},
pdfauthor={Michael D. Shell},
pdfkeywords={Class, IEEE, IEEE\_lsens, IEEE Sensors Letters, LaTeX, Typesetting, TeX}}

\begin{document}

\markboth{Vol.~1, No.~3, July~2017}{0000000}


%
\title{MuSFF: A Multispectral Feature Fusion Framework for Classification of Naturally and Artificially Ripened Neelam Mangoes}

%

\title{MuSFF: A Multispectral Feature Fusion Framework for Classification of Naturally and Artificially Ripened Neelam Mangoes}

\author{
Neha Naik,
Narayan Vetrekar\thanks{Corresponding author: Narayan Vetrekar (e-mail: vetrekarnarayan@unigoa.ac.in).},
Rajendra Gad,
and Raghavendra Ramachandra
}

\date{}

\maketitle

\begin{abstract}
The extensive use of artificial ripening agents has increased the need for precise, non-destructive methods for fruit quality and safety assessment. This study presents a multispectral imaging-based approach for distinguishing naturally and artificially ripened Neelam mangoes using images acquired at eight wavelengths between 530 and 1000~nm. A total of 64,000 multispectral sample images from two ripening categories constitute the newly introduced Spectral Neelam Mango (SpecNM) dataset. We propose a Multispectral Feature Fusion Framework (MuSFF) that combines local phase and texture descriptors extracted using LPQ and BSIF, respectively, across the eight spectral bands, followed by classification using a lightweight classifier. Evaluated using ten repeated fruit-level train--test splits, MuSFF achieved a mean classification accuracy of $95.45\pm2.76\%$ and an F1-score of $95.45\pm2.77\%$. These results demonstrate the potential of multispectral imaging and complementary feature fusion for non-destructive classification of natural and artificial ripening in Neelam mangoes.
\end{abstract}


\section{Introduction}

Neelam mangoes are rich in nutrients and antioxidants associated with reduced risks of cardiovascular, cancer, and neurological diseases. As climacteric fruits, they continue ripening after harvest through natural ethylene production, while artificial ripening is widely used to meet market demand. Calcium carbide (\ch{CaC2}), banned or restricted in many regions, remains popular due to its low cost and accessibility. It releases acetylene (\ch{C2H2}), accelerating ripening but posing potential gastrointestinal, neurological, and carcinogenic risks \cite{velasquez2024new}. Reliable discrimination between naturally and artificially ripened mangoes is therefore essential.

Visual inspection is subjective and may not reliably identify artificial ripening \cite{article,zaukuu2024combining}. Laboratory-based chemical and molecular methods require skilled personnel, controlled conditions, and destructive pulp extraction, limiting rapid, large-scale application \cite{li2025enhanced,Wang}. Multispectral imaging (MSI) offers a non-destructive alternative by capturing spatial and wavelength-dependent surface information. Previous studies demonstrated low-cost multispectral sensing for in-field ripeness assessment \cite{LAURETTI} and deep-learning-based mango and fruiting-stem detection using an improved YOLOv8 model \cite{GU2024109512}. This study uses a custom-built multispectral sensor \cite{vetrekar2022collaborative} to image Neelam mangoes at eight spectral bands (530–1000 nm), capturing complementary ripening-related characteristics \cite{Vetrekar2023MultilevelFO}. The resulting Spectral Neelam Mango (SpecNM) dataset contains 64,000 images of naturally and artificially ripened mangoes \cite{amoriello2025vis}. To address single-band analysis and redundant spectral fusion, we propose MuSFF (Deep Multispectral Feature-Fusion Framework), combining local phase and texture descriptors across all eight bands with a lightweight classifier to non-destructively distinguish naturally and artificially ripened Neelam mangoes.

The major contributions of this work are summarized as follows:
\begin{itemize}
    \item An eight-band multispectral imaging configuration (530--1000 nm) is employed for non-destructive discrimination between naturally and artificially ripened Neelam mangoes.
   
    \item A Spectral Neelam Mango (SpecNM) database comprising 64,000 ROI images across eight spectral bands is introduced for Neelam mango ripening classification, with the dataset and implementation code to be publicly available for research purposes (\url{https://sites.google.com/view/speciblab/research/specnm?authuser=1}).
    \item A lightweight Multispectral Feature Fusion Framework (MuSFF) is proposed, integrating complementary LPQ and BSIF descriptors across spectral bands.
    \item Handcrafted and deep learning feature-based SVM baselines are evaluated using individual and fused spectral bands to benchmark the proposed framework.
\end{itemize}

The organization of the paper is as follows :
Section~\ref{sec:sensor-development} describes the spectral imaging sensor and SpecNM dataset. Section~\ref{sec:methodology} outlines the proposed MuSFF architecture. Section~\ref{sec:resultss} presents experiments and results, followed by Section~\ref{sec:conclusion}, which concludes the paper.
\vspace{-3mm}
\section{Spectral Imaging Sensor}
\label{sec:sensor-development}
\vspace{-2mm}
A custom-built spectral imaging system acquired images at eight VIS–NIR wavelengths (530, 590, 650, 710, 770, 890, 950, and 1000 nm) to capture complementary spectral responses for classifying naturally and artificially ripened Neelam mangoes. It comprises a 1.3 MP BCi5-U-M-40-LP CMOS sensor (1280 × 1024 pixels; 400–1000 nm sensitivity), an Apo-Xenoplan 2.8/50 C-mount lens, and discrete bandpass filters operated sequentially via a dedicated SDK.
\subsection{Spectral Neelam Mango (SpecNM) Database}
\label{ssec:database}

Data from naturally and artificially ripened Neelam mangoes were collected using a custom-built spectral imaging system. The experimental protocol is comprised of sample preparation, data acquisition, and preprocessing.

\textit{Sample Preparation}: One hundred Neelam mangoes were divided equally into naturally ripened (\textit{Nat-Ripe}) and artificially ripened (\textit{Art-Ripe}) groups. Nat-Ripe mangoes were allowed to ripen naturally, whereas Art-Ripe mangoes were exposed to acetylene gas (\ch{C2H2}) generated by reacting 40~g of calcium carbide (\ch{CaC2}) with 10~L of water in a sealed chamber. Both groups were maintained under controlled temperature and humidity conditions for 2--3 days before imaging. The chemical reaction for acetylene generation is:
\begin{equation}
\ce{CaC2 + 2H2O -> C2H2 + Ca(OH)2}
\label{eq:chemical_reaction}
\end{equation}

\begin{table}[ht]
\centering
\caption{Sample images acquired under the SpecNM database.}
\renewcommand{\arraystretch}{1.2}
\resizebox{\linewidth}{!}{%
\begin{tabular}{|c|c|c|c|c|c|c|c|}
\hline
\textbf{SpecNM Database} & \textbf{Neelam Mango} & \textbf{Session} & \textbf{Samples} & \textbf{Bands} & \textbf{Sides} & \textbf{Regions} & \textbf{Total Samples} \\
\hline
Nat-Ripened & 50 & 2 & 2 & 8 & 2 & 10 & 32000 \\
\hline
Art-Ripened & 50 & 2 & 2 & 8 & 2 & 10 & 32000 \\
\hline
\multicolumn{7}{|c|}{\textbf{Overall Total}} & \textbf{64000} \\
\hline
\end{tabular}}
\label{tab:SNM_details}
\end{table}

\begin{figure}[htbp]
    \centering
    \includegraphics[width=\linewidth]{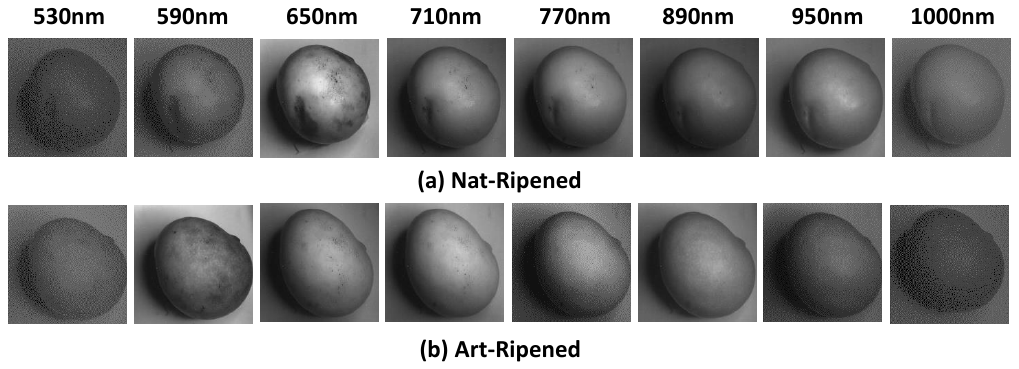}
    \caption{Naturally and artificially ripened Neelam mango images collected across eight spectral bands (530--1000~nm).}
    \label{fig:neelam_database}

\end{figure}

\textit{Data Acquisition and Preprocessing}: Spectral images were acquired across eight VIS--NIR bands (530--1000~nm) from both fruit surfaces over two sessions, with two captures per fruit. Ten \(151\times151\)-pixel ROIs were manually cropped from each fruit region, followed by independent histogram equalization of each band. As the ROIs contained only fruit regions, background removal and additional denoising were unnecessary. The resulting SpecNM database comprises 64,000 ROI images (32,000 per category). Dataset details and representative samples are provided in Table~\ref{tab:SNM_details} and Figure~\ref{fig:neelam_database}, respectively.

The 100 mangoes were partitioned at the fruit level into 60 training (30 per class) and 40 testing fruits (20 per class), ensuring no fruit-level overlap within each trial. This separation was maintained across ten repeated trials, with the same 100 mangoes reused under different random train--test assignments. The study considers one mango variety under natural- and artificial-ripening conditions.

\section{Proposed Multispectral Feature Fusion Framework (MuSFF)}
\label{sec:methodology}

\begin{figure*}[t]
    \centering
    \includegraphics[width=1\textwidth]{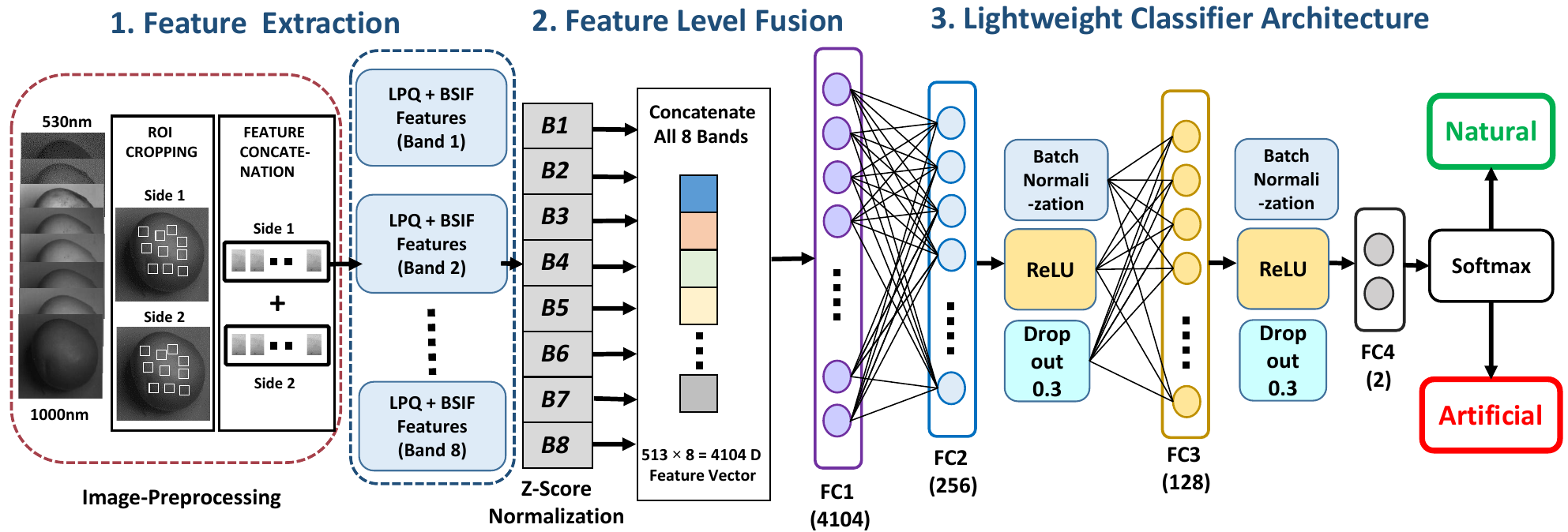}
    \caption{Proposed Multispectral Feature Fusion Framework (MuSFF) architecture for detecting artificially ripened Neelam Mango}
    \label{fig:proposed_framework}
    
\end{figure*}

MuSFF combines local phase and texture features extracted using LPQ and BSIF, respectively, across eight spectral bands, followed by classification using a lightweight classifier to distinguish naturally and artificially ripened Neelam mangoes (Fig.~\ref{fig:proposed_framework}). The SpecNM database comprises eight spectral bands, represented as
\begin{equation}
S(u,v)=[s_1(u,v),\ldots,s_8(u,v)]\in\mathbb{R}^{8},
\label{eq:spectral_cube}
\end{equation}
where $(u,v)$ denote spatial coordinates and $s_k(u,v)$ represents the pixel intensity at the $k^{\mathrm{th}}$ spectral band.

Histogram equalization was independently applied to each spectral band. Ten non-overlapping $151\times151$-pixel ROIs were manually selected from each fruit side using identical coordinates across all eight bands. The ten ROIs from each side were concatenated horizontally, and the resulting representations from both sides were combined to obtain a $151\times3020$ representation per band:
\begin{equation}
F_k=Q_k^{(a)}\oplus Q_k^{(b)}
\in\mathbb{R}^{151\times3020},
\label{eq:two_side_concatenation}
\end{equation}
where $Q_k^{(a)}$ and $Q_k^{(b)}$ denote the horizontally concatenated ROIs from the two fruit sides, and $\oplus$ denotes concatenation.

LPQ captures local phase information, whereas BSIF represents discriminative texture patterns. LPQ employs a $3\times3$ window and produces a 256-dimensional histogram. BSIF uses eight $7\times7$ filters with replicated boundary handling and zero-threshold binarization, producing a 257-dimensional probability-normalized histogram. The resulting descriptors are concatenated, with LPQ features followed by BSIF features, to obtain 513 features per spectral band:
\begin{equation}
f_b=f_{\mathrm{LPQ}}^b\oplus f_{\mathrm{BSIF}}^b.
\label{eq:band_feature_fusion}
\end{equation}

The eight feature vectors are subsequently concatenated in ascending wavelength order (530, 590, 650, 710, 770, 890, 950, and 1000~nm), yielding a 4104-dimensional feature vector.

The dataset was partitioned at the fruit level into 60 training fruits (30 per class) and 40 test fruits (20 per class), ensuring that images from the same fruit did not appear in both sets.

Z-score normalization is performed using statistics estimated exclusively from the fitting data:
\begin{equation}
\hat{f}_j=\frac{f_j-\mu_j}{\sigma_j},
\label{eq:zscore}
\end{equation}
where $\mu_j$ and $\sigma_j$ denote the means and standard
deviations estimated exclusively from the fitting subset.
For each of the ten fruit-level splits, these statistics were
recomputed independently and applied unchanged to the
corresponding validation and test subsets.

The normalized feature vector is passed to a lightweight classifier comprising batch-normalization, ReLU, and dropout ($0.30$) layers, followed by a two-neuron Softmax output layer for the natural and artificial classes:
\begin{equation}
P(c)=\frac{\exp(z_c)}
{\sum_{j=1}^{2}\exp(z_j)},
\quad c\in\{1,2\},
\label{eq:softmax}
\end{equation}
where $z_c$ denotes the output logit for class $c$. The network is trained using Adam with a learning rate of $3\times10^{-4}$, a batch size of 16, L2 regularization of $10^{-4}$, and a maximum of 150 epochs.

Four network architectures were evaluated: $(4104\text{--}128\text{--}64\text{--}2)$, $(4104\text{--}256\text{--}128\text{--}2)$, $(4104\text{--}512\text{--}256\text{--}2)$, and $(4104\text{--}256\text{--}128\text{--}64\text{--}2)$.

In each trial, the 60-fruit training pool was divided into 48 fitting and 12 validation fruits (24 and 6 per class), with 40 reserved for testing. Identical fruit-level partitions were used for all four architectures. Validation loss guided checkpoint selection and early stopping (patience = 10), while architecture selection used validation Macro-F1, followed by accuracy and network size. Across ten trials, the architectures achieved mean test accuracies of $91.50\%$, $95.45\%$, $94.50\%$, and $95.45\%$, respectively. Thus, $(4104\text{--}256\text{--}128\text{--}2)$ was selected, matching the deeper architecture's accuracy with one fewer hidden layer. It achieved mean validation accuracy and Macro-F1 of $96.46\pm4.29\%$ and $96.44\pm4.31\%$, respectively, and was selected in 9 of 10 trials (90\%).

For trial $t$, test accuracy is calculated as
\begin{equation}
A_t =
\frac{N_{\mathrm{correct},t}}
{N_{\mathrm{total},t}}
\times 100,
\label{eq:trial_accuracy}
\end{equation}
where $N_{\mathrm{correct},t}$ and $N_{\mathrm{total},t}$ denote the numbers of correctly classified and total test samples, respectively.

\section{Experiments and Results}
\label{sec:resultss}
MuSFF was evaluated over ten repeated random fruit-level train--test splits, with the same 100 mangoes reused across splits, potentially introducing statistical dependence. Baselines included LBP-SVM, HOG-SVM, GIST-SVM, and LG-SVM across all eight bands (linear SVM, $C=1$), AlexNet CONV5/FC6, pretrained ResNet-50 and EfficientNet-B7 features with SVM classifiers, and two-level Daubechies-2 (\textit{db2}) inter-band wavelet fusion. In contrast, MuSFF fuses LPQ and BSIF descriptors across all eight bands using a lightweight classifier.

\begingroup

\begin{table*}[!t]
\centering
\caption{Classification performance across individual spectral bands and DWT fusion. Values represent mean $\pm$ standard deviation (\%) over ten repeated train--test splits.}
\label{tab:performance}
\scriptsize
\setlength{\tabcolsep}{4pt}
\renewcommand{\arraystretch}{1.05}
\resizebox{\textwidth}{!}{%
\begin{tabular}{|c|c|c|c|c|c|c|c|c|c|c|}
\hline
\multirow{2}{*}{\textbf{Method}} &
\multirow{2}{*}{\textbf{Metric}} &
\multicolumn{8}{c|}{\textbf{Spectral Bands (nm)}} &
\multirow{2}{*}{\textbf{DWT Fusion}} \\
\cline{3-10}
&& \textbf{530} & \textbf{590} & \textbf{650} & \textbf{710}
& \textbf{770} & \textbf{890} & \textbf{950} & \textbf{1000} & \\
\hline\hline

\multirow{2}{*}{LBP-SVM}
& Accuracy &73.15$\pm$3.28 &77.80$\pm$2.25 &75.95$\pm$2.11 &82.95$\pm$3.22 &77.75$\pm$2.90 &88.60$\pm$1.76 &87.10$\pm$2.38 &88.60$\pm$1.19 &80.35$\pm$2.44\\
\cline{2-11}
& F1-score &74.38$\pm$3.63 &78.32$\pm$2.12 &76.65$\pm$2.11 &83.68$\pm$2.56 &78.89$\pm$3.21 &88.53$\pm$1.99 &87.34$\pm$2.41 &88.40$\pm$1.25 &80.99$\pm$2.50\\
\hline\hline

\multirow{2}{*}{HOG-SVM}
& Accuracy &68.35$\pm$3.65 &69.15$\pm$3.59 &60.10$\pm$2.73 &67.45$\pm$2.79 &69.90$\pm$2.86 &77.75$\pm$1.65 &75.05$\pm$3.41 &85.15$\pm$3.18 &71.26$\pm$3.10\\
\cline{2-11}
& F1-score &69.52$\pm$3.20 &69.52$\pm$3.58 &59.40$\pm$2.75 &68.47$\pm$3.28 &71.80$\pm$2.18 &78.09$\pm$1.76 &75.87$\pm$3.71 &85.21$\pm$3.08 &72.07$\pm$3.00\\
\hline\hline

\multirow{2}{*}{GIST-SVM}
& Accuracy &66.35$\pm$3.68 &64.65$\pm$3.90 &66.50$\pm$1.81 &70.95$\pm$4.70 &71.10$\pm$3.79 &80.60$\pm$3.97 &80.05$\pm$2.87 &85.40$\pm$2.55 &71.57$\pm$3.42\\
\cline{2-11}
& F1-score &68.08$\pm$4.17 &64.87$\pm$4.24 &67.27$\pm$3.04 &72.33$\pm$4.26 &72.62$\pm$3.74 &80.65$\pm$3.47 &80.52$\pm$2.50 &85.12$\pm$3.01 &72.30$\pm$3.68\\
\hline\hline

\multirow{2}{*}{LG-SVM}
& Accuracy &71.70$\pm$3.91 &70.65$\pm$3.61 &75.00$\pm$2.38 &80.35$\pm$3.34 &82.75$\pm$1.96 &87.15$\pm$1.90 &82.05$\pm$2.50 &91.10$\pm$2.42 &78.61$\pm$2.94\\
\cline{2-11}
& F1-score &71.91$\pm$3.81 &71.16$\pm$3.81 &74.95$\pm$3.20 &80.95$\pm$3.12 &82.71$\pm$2.20 &87.08$\pm$2.05 &81.98$\pm$2.31 &91.03$\pm$2.27 &78.77$\pm$3.01\\
\hline\hline

\multirow{2}{*}{AN-CONV5-SVM}
& Accuracy &72.65$\pm$4.37 &72.95$\pm$4.84 &72.95$\pm$4.62 &77.95$\pm$2.64 &76.40$\pm$3.24 &82.90$\pm$3.03 &83.05$\pm$2.71 &89.00$\pm$2.85 &77.23$\pm$2.92\\
\cline{2-11}
& F1-score &72.53$\pm$4.42 &72.82$\pm$4.89 &72.78$\pm$4.73 &77.84$\pm$2.73 &76.31$\pm$3.31 &82.86$\pm$3.04 &83.01$\pm$2.73 &88.98$\pm$2.85 &77.13$\pm$2.94\\
\hline\hline

\multirow{2}{*}{AN-FC6-SVM}
& Accuracy &69.30$\pm$4.32 &69.65$\pm$4.53 &70.20$\pm$2.84 &77.10$\pm$3.10 &75.00$\pm$2.88 &81.55$\pm$1.74 &78.10$\pm$2.99 &88.20$\pm$1.34 &74.85$\pm$1.18\\
\cline{2-11}
& F1-score &69.19$\pm$4.33 &69.53$\pm$4.53 &70.08$\pm$2.87 &76.99$\pm$3.09 &74.94$\pm$2.87 &81.50$\pm$1.77 &78.02$\pm$3.04 &88.17$\pm$1.34 &74.58$\pm$1.20\\
\hline\hline

\multirow{2}{*}{ResNet-50-SVM}
& Accuracy &65.95$\pm$2.92 &67.35$\pm$3.31 &68.50$\pm$3.55 &70.20$\pm$3.71 &71.35$\pm$1.87 &73.10$\pm$3.96 &74.40$\pm$3.14 &83.15$\pm$2.35 &70.54$\pm$2.74\\
\cline{2-11}
& F1-score &65.73$\pm$3.01 &67.56$\pm$3.36 &68.30$\pm$3.60 &70.09$\pm$3.81 &71.28$\pm$1.84 &73.06$\pm$3.95 &74.34$\pm$3.17 &83.15$\pm$2.35 &70.42$\pm$2.75\\
\hline\hline

\multirow{2}{*}{EfficientNet-B7-SVM}
& Accuracy &72.50$\pm$2.12 &75.15$\pm$2.79 &73.45$\pm$3.41 &81.50$\pm$3.01 &82.40$\pm$1.56 &87.10$\pm$2.67 &83.00$\pm$2.81 &90.80$\pm$2.81 &79.31$\pm$2.54\\
\cline{2-11}
& F1-score &72.41$\pm$2.10 &75.04$\pm$2.84 &73.25$\pm$3.50 &81.47$\pm$3.01 &82.35$\pm$1.57 &87.08$\pm$2.67 &82.96$\pm$2.83 &90.79$\pm$2.81 &79.24$\pm$2.56\\
\hline\hline

\multirow{2}{*}{\textbf{Proposed MuSFF}}
& Accuracy
& \multicolumn{9}{c|}{\textbf{95.45$\pm$2.76 [95\% Confidence Interval: 93.47--97.43]}}\\
\cline{2-11}
& F1-score
& \multicolumn{9}{c|}{\textbf{95.45$\pm$2.77 [95\% Confidence Interval: 93.46--97.43]}}\\
\hline

\end{tabular}%
}
\end{table*}

\endgroup

\begin{figure}[t]
    \centering
    \includegraphics[width=\linewidth]{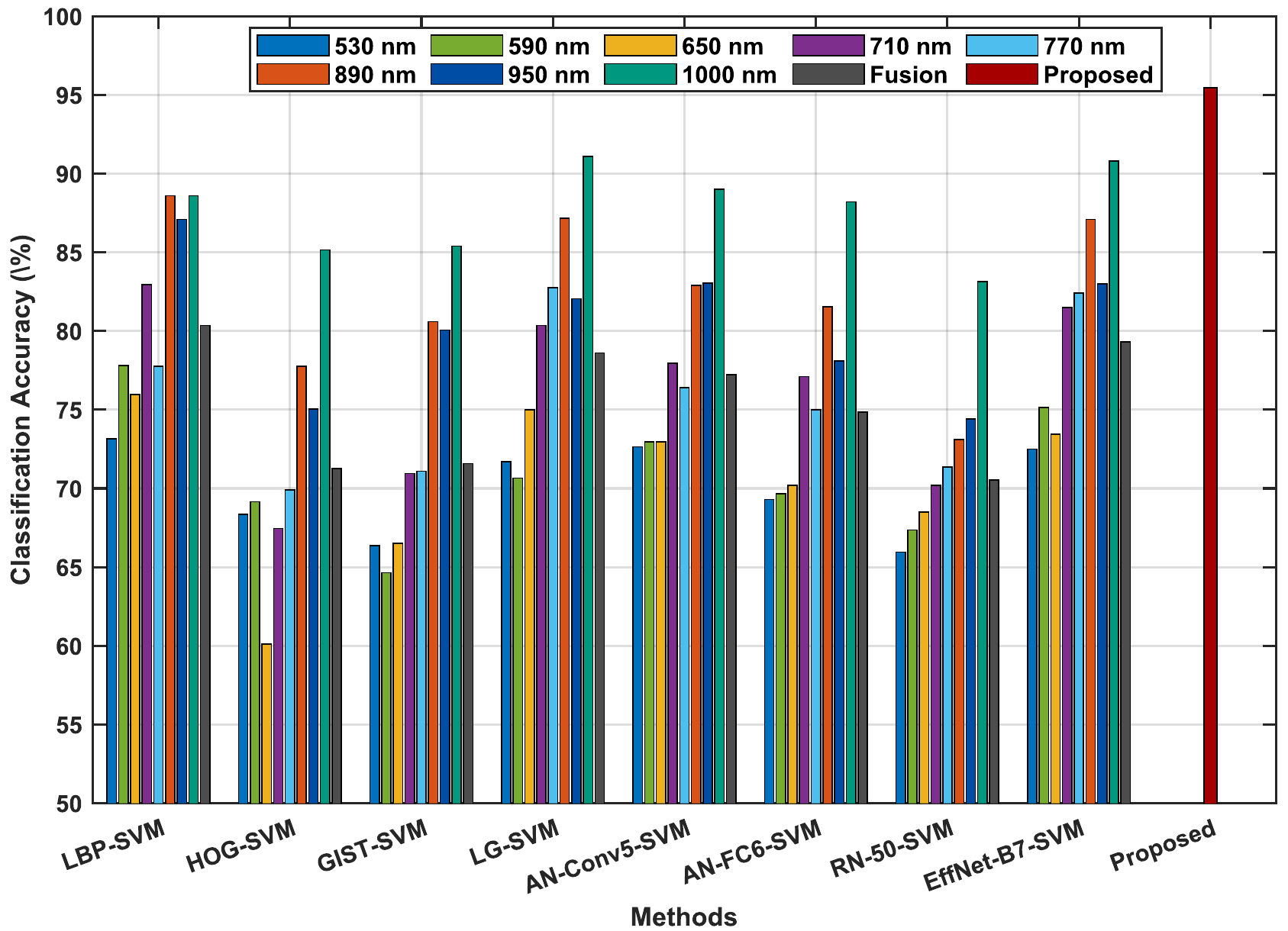}
    \caption{
Average classification accuracy (\%) of handcrafted features, deep features, and two-level DWT fusion methods on the Neelam mango dataset. AN-CONV5 and AN-FC6 denote AlexNet CONV5 and FC6 features, respectively, while RN50 and EffNetB7 denote ResNet-50 and EfficientNet-B7 features, respectively.}
    \label{fig:bargraph}
\end{figure}

\begin{table}[!htbp]
\centering

\caption{LPQ–BSIF feature ablation using a lightweight classifier across ten repeated fruit-level splits.}
\label{tab:ablation_2}
\small
\resizebox{\columnwidth}{!}{%
\begin{tabular}{lcc}
\hline
Feature configuration & Accuracy (\%) & F1-score (\%) \\
\hline
LPQ-only with lightweight classifier
& $82.00 \pm 5.50$ & $81.83 \pm 4.87$ \\

BSIF-only with lightweight classifier
& $83.66 \pm 5.73$ & $82.71 \pm 5.11$ \\

\textbf{LPQ+BSIF (MuSFF)}
& \textbf{$95.45 \pm 2.76$}
& \textbf{$95.45 \pm 2.77$} \\

\hline
\end{tabular}%
}

\end{table}

Table~\ref{tab:performance} and Fig.~\ref{fig:bargraph} show that LG-SVM at 1000~nm achieved the best individual-band baseline ($91.10\pm2.42\%$ accuracy; $91.03\pm2.27\%$ F1-score). LBP-SVM, HOG-SVM, and GIST-SVM achieved accuracies of $88.60\pm1.19\%$, $85.15\pm3.18\%$, and $85.40\pm2.55\%$, respectively, while deep-feature baselines ranged from $83.15\pm2.35\%$ to $90.80\pm2.81\%$. For DWT fusion, LBP-SVM performed best ($80.35\pm2.44\%$).  LPQ--BSIF achieved $95.45\pm2.76\%$ accuracy and $95.45\pm2.77\%$ F1-score, outperforming individual descriptors (Table~\ref{tab:ablation_2}).

Spectral signatures indicated surface-reflectance differences, particularly at 890 and 1000~nm. MuSFF achieved $95.45\pm2.76\%$ accuracy, $95.45\pm2.78\%$ precision, $95.35\pm2.89\%$ recall, and $95.45\pm2.77\%$ F1-score, with 95\% confidence intervals of 93.47--97.43\% for accuracy and 93.46--97.43\% for F1-score. It improved over LG-SVM at 1000~nm by 4.35 and 4.42 percentage points in accuracy and F1-score, respectively, and over AlexNet Conv5+FC6 fusion ($93.90\%$ accuracy) by 1.55 percentage points; however, this modest gain does not establish a decisive advantage. The end-to-end eight-channel CNN achieved $90.40\pm5.40\%$ accuracy and $90.30\pm5.54\%$ F1-score, while CNN-derived features with linear SVM achieved $92.40\pm3.50\%$ and $92.39\pm3.52\%$, respectively. Finally, leave-one-band-out analysis showed that excluding 950~nm reduced accuracy from 95.45\% to 93.80\%, indicating its strongest contribution among the evaluated bands. Nevertheless, the reported mean accuracy of 95.45\% reflects performance under the controlled laboratory conditions of this study and should not be interpreted as field-ready performance. The evaluation is limited to 100 Neelam mangoes of a single variety; generalization across varieties and practical imaging environments requires further validation.


\subsection{Comparative Performance Analysis and Targeted Band Evaluation}
\label{subsec:band_analysis}

Compared with LG-SVM at 1000 nm, MuSFNet improved accuracy and F1-score by 4.35 and 4.42 percentage points, respectively. 
Fruit-level separation was maintained within each trial; however, the same 100 mangoes were reused across trials, so performance differences are reported descriptively. Permutation importance ranked 950 nm ($8.37\pm2.99$ pp) highest, followed by 1000 nm ($6.61\pm2.58$), 890 nm ($3.92\pm1.42$), 710 nm ($3.34\pm2.17$), 650 nm ($1.00\pm1.08$), 530 nm ($0.94\pm1.10$), 590 nm ($0.12\pm0.55$), and 770 nm ($-0.24\pm1.01$). Permutation importance measures the trained model's sensitivity to disrupted band features without retraining, whereas leave-one-band-out (LOBO) analysis measures the effect of band removal followed by retraining. Thus, the high importance of 950 nm alongside a 1.65-percentage-point LOBO accuracy reduction is not contradictory, as retraining may exploit overlapping information from other bands. Similarly, the negative importance of 770 nm and the 0.60-percentage-point accuracy increase after its removal indicate limited additional discriminative contribution rather than inherent detriment.

A lightweight classifier using 890 and 1000~nm achieved $92.85\pm1.76\%$ accuracy, compared with $90.45\pm1.61\%$ for 1000~nm alone and $95.45\pm2.76\%$ for all eight bands. The NIR region includes a water-related absorption feature around 970~nm and reported sugar-related features in the short-wavelength NIR range \cite{Kaur2022,Golic2003}; however, their contributions to mango reflectance were not chemically verified. The contributions of the 890, 950, and 1000~nm bands should be interpreted in the context of the combined spectral response of the imaging system, including the sensor, lens, and optical filters. These differences represent empirically discriminative features rather than direct evidence of biochemical changes. Furthermore, the $95.45\%$ mean accuracy reflects performance under controlled experimental conditions and does not establish field generalisation. Future work will focus on extending validation across mango varieties, orchards, seasons, and maturity stages, while incorporating biochemical measurements and varied acquisition conditions to assess the robustness and generalisability of the proposed approach.

\section{Conclusion}
\label{sec:conclusion}
This work presents MuSFF, a multispectral feature-fusion framework for non-destructive classification of naturally and artificially ripened Neelam mangoes. It combines LPQ-based local phase and BSIF-based texture features across eight VIS--NIR bands into a 4104-dimensional representation, classified using a lightweight neural network. Across ten repeated fruit-level train--test splits, MuSFF achieved $95.45\pm2.76\%$ accuracy and $95.45\pm2.77\%$ F1-score. Comparisons with individual-band descriptors, wavelet fusion, and deep-learning approaches demonstrate its effectiveness under controlled conditions. Wavelength analysis highlights the contribution of longer-wavelength bands and the complementary phase and texture information. The study is limited to 100 Neelam mangoes, with the same fruits reused across splits. Future work will explore independent datasets, additional varieties, field conditions, and biochemical measurements.
\section*{Acknowledgment}

\addcontentsline{toc}{section}{Acknowledgment}

\scriptsize
\color{black}
This work is supported by Department of Science \& Technology
(DST), India (Grant No. SP/YO/2021/2023(C)) and the Goa State Research Foundation (GSRF), Goa, India.

\normalsize
\color{black}

%
%


\color{black}
\bibliographystyle{IEEEtran}
\bibliography{References}

\end{document}